\documentclass[letterpaper]{article} 
\usepackage{aaai2027}  
\usepackage[hyphens]{url}  
\usepackage{graphicx} 
\usepackage{natbib}  
\usepackage{caption} 
\usepackage{booktabs}
\usepackage{amsmath,amssymb,amsthm,mathtools,bm}
\newtheorem{theorem}{Theorem}
\newtheorem{proposition}{Proposition}

\newcommand{\R}{\mathbb{R}}
\newcommand{\E}{\mathbb{E}}

\newcommand{\Law}{\mathcal{L}}
\newcommand{\U}{\mathcal{U}}
\newcommand{\Q}{\mathsf{Q}}
\newcommand{\PP}{\mathsf{P}}
\newcommand{\A}{\mathcal{A}}
\newcommand{\dd}{\mathrm{d}}
\newcommand{\W}{\mathsf{W}}
\newcommand{\ED}{\mathcal{E}}
\newcommand{\tr}{\operatorname{tr}}
\newcommand{\Cov}{\operatorname{Cov}}
\newcommand{\risk}{\mathcal{R}}
\newcommand{\cost}{\mathcal{C}}
\newcommand{\eps}{\varepsilon}

\title{PACES: Probabilistic Amortized Completion via Energy-Score Guidance\\
for Time Series with Frozen Diffusion Models}
\author{Yilie Huang}
\affiliations{
    Department of Applied Mathematics, The Hong Kong Polytechnic University, Hong Kong\\
    yilie.huang@polyu.edu.hk
}

\newcommand{\LossWinsCRPS}{24/24}
\newcommand{\LossMeanGain}{14.9}
\newcommand{\TopMean}{48/48}
\newcommand{\TopReliable}{44/48}
\newcommand{\GainReplAir}{31--37}
\newcommand{\GainReplHouse}{4--6}
\newcommand{\GainReplMetr}{27--32}
\newcommand{\CovRangeMSE}{.22--.65}
\newcommand{\CovRangeRepl}{.00--.03}
\newcommand{\ExtSADIHouseClosed}{59--70}
\newcommand{\ExtCSDIWinsTotal}{11/12}
\newcommand{\RankOuterMSEAir}{43}
\newcommand{\RankOuterCAPSAir}{12}
\newcommand{\RankOuterMSEHouse}{83}
\newcommand{\RankOuterCAPSHouse}{11}
\newcommand{\CostCAPSAir}{0.17}

\newcommand{\CostCSDIAirFifty}{13.5}
\newcommand{\CostRatioEqualSteps}{33}
\newcommand{\CostRatioNative}{77}
\newcommand{\CostCtrlTrain}{29--49 min}

\newcommand{\CostSADITrainHours}{12.8}

\newcommand{\ActorParamsRange}{29--35K}
\newcommand{\ActorFracRange}{1.7--2.1}
\newcommand{\BrMSECollapse}{99.2}
\newcommand{\BrMSEED}{0.912}
\newcommand{\BrCAPSPriorED}{0.069}
\newcommand{\BrCAPSReplED}{0.047}
\newcommand{\RevFreeMass}{0.40/0.37}
\newcommand{\RevMSEBrier}{0.051}
\newcommand{\RevCAPSPriorEightBrier}{0.016}
\newcommand{\RevCAPSReplBrier}{0.025}
\newcommand{\RevExactCAPSReplED}{0.049}
\newcommand{\RevExactReplED}{0.849}
\newcommand{\RevExactDPSED}{0.533}
\newcommand{\AblFullED}{0.069}
\newcommand{\AblNoRepED}{0.955}
\newcommand{\AblFullCov}{0.070}
\newcommand{\AblNoRepCov}{0.693}
\newcommand{\AblNoRepRevMass}{0.003}
\newcommand{\AblNoRepRevCov}{0.612}
\newcommand{\AblMTwoRange}{0.069--0.220}
\newcommand{\AblMEightED}{0.021}
\newcommand{\AblKTransfer}{0.072/0.069/0.073}
\newcommand{\LgSReplWQThirtyTwo}{0.255}
\newcommand{\LgSDPSWQThirtyTwo}{0.196}
\newcommand{\LgSMSEReplCovQThirtyTwo}{0.652}
\newcommand{\LgSMSEReplMeanQThirtyTwo}{0.054}
\newcommand{\LgSCAPSPriorWQThirtyTwo}{0.104}
\newcommand{\LgSCAPSReplWQThirtyTwo}{0.093}
\newcommand{\LgSCAPSReplCovQThirtyTwo}{0.009}
\newcommand{\LgSCAPSReplMeanQThirtyTwo}{0.066}
\newcommand{\LgSBetaLowWRange}{0.095--0.100}
\newcommand{\LgSBetaHighWRange}{0.142--0.157}
\newcommand{\LgSBetaDefaultWRange}{0.101--0.108}
\newif\ifCfgAny \CfgAnytrue
\newif\ifCfgMetrAttn \CfgMetrAttntrue
\newif\ifCfgAirLong \CfgAirLongtrue
\newif\ifCfgHouseLong \CfgHouseLongtrue
\newif\ifCfgAirAttn \CfgAirAttnfalse
\newif\ifCfgHouseAttn \CfgHouseAttnfalse
\newcommand{\CfgChoiceList}{the channel-attention controller on METR-LA (validation CRPS 5.9\% lower) and twice the number of updates on Air Quality (6.6\% lower) and Household (1.04\% lower)}
\newcommand{\MinCovBelowCSDI}{12/12}
\newcommand{\MinCovMaxCAPSRepl}{0.026}
\newcommand{\MinAirFortyOverRepl}{36.9}
\newcommand{\MinAirFortyOverDPS}{19.9}
\newcommand{\MinRefSeeds}{CSDI: one; SADI: one; FENCE: three; SSOL: three}

\begin{document}
\maketitle

\begin{abstract}
We study probabilistic imputation and completion of partially observed time series with pretrained diffusion models. Since a partial observation is often consistent with several plausible trajectories, the natural target is the conditional distribution of the missing values, but guidance methods are usually trained with pointwise reconstruction losses that favor a single completion. In this paper, we propose Probabilistic Amortized Completion via Energy-Score Guidance (PACES), which keeps the pretrained model frozen and learns a small reusable guidance module offline with a strictly proper objective estimated without bias from as few as two generated trajectories, so that no instance-specific optimization is needed at deployment. We prove that pointwise squared error collapses the optimal distribution to the conditional mean, whereas our objective identifies the true conditional distribution, and we establish guarantees for finite-ensemble learning and controller approximation. On synthetic systems whose conditional distributions are known exactly, PACES recovers the multimodal uncertainty that pointwise training misses. On environmental sensing, household energy, and traffic benchmarks with three training seeds, it attains the best value among methods that reuse the same pretrained model in \TopMean{} comparisons under four distributional scores, including for missing blocks longer than those seen in training. Reusable distributional guidance offers a principled middle ground between training-free conditioning and task-specific retraining.
\end{abstract}

\section{Introduction}

Time-series completion arises when a sensor network goes dark for six hours, when a clinical channel drops during an unstable episode, or when an observed history is compatible with several futures. The observed values then usually support more than one hidden trajectory, so the target is their \emph{conditional law} and not a single reconstruction. Formally, we write a multivariate time series as $X^\dagger\in\R^d$ with $d=DL$ for $D$ channels and $L$ time points. A completion task reveals $Y=HX^\dagger$, where $H$ selects the observed entries, as in pointwise missingness, prefixes, asynchronous timestamp--channel pairs, or blackouts. Our theory covers any full-row-rank linear operator $H$, and our implementation and experiments use selection masks. The target is then
\begin{equation}
  \PP^\star_\xi := \Law\!\big(X^\dagger\mid \Xi=\xi\big),
  \qquad \xi=(H,Y,C),
  \label{eq:true-posterior}
\end{equation}
where $C$ collects timestamps, channel identities, and static covariates. The conditional mean is optimal for squared prediction error \citep{gneiting2011point} and can still be implausible. In a two-regime system, for example, it lies between the modes and belongs to neither, and it says nothing about the tail probabilities, predictive intervals, or scenario diversity needed for downstream decisions. Accounting for uncertainty is also important in financial decision-making, including mean--variance portfolio selection \citep{huang2026mv} and asset--liability management \citep{huang2025alm}, where objectives depend on variability as well as expected outcomes.

Two approaches are common in probabilistic time-series completion. Conditional Score-Based Diffusion Models for Probabilistic Time Series Imputation (CSDI) \citep{tashiro2021csdi} and structured state-space diffusion models (SSSD) \citep{alcaraz2022sssd} train task-specific conditional denoisers, which are powerful but usually tied to a given task distribution, operator family, or missingness pattern. Inference-time guidance instead reuses an unconditional prior without learning \citep{kollovieh2023tsdiff,cao2025timedit,chung2023dps,lugmayr2022repaint}, but it often needs per-instance tuning or extra computation. We study a third setting, in which a frozen generative prior is steered by a small reusable controller trained offline. This mechanism was previously used for image inpainting with a pointwise terminal loss \citep{aid2026}. Our main comparisons therefore reuse the same frozen backbone, and CSDI and other retrained conditional models serve as external references for the trade-off between quality and sampling time.

Moving this mechanism to probabilistic time-series completion changes what the controller has to estimate. At deployment the noise of the generator is independent of the hidden target given the context, and we show that under this information structure the population squared loss is uniquely minimized by a point mass at the conditional mean (Proposition~\ref{prop:mse-collapse}). A nondegenerate conditional distribution therefore has a larger squared-error risk than its own mean, so a target-independent generator trained with a pointwise terminal loss cannot consistently estimate \eqref{eq:true-posterior}.

We propose \textbf{PACES} (Probabilistic Amortized Completion via Energy-Score Guidance). The probability-flow ordinary differential equation (ODE) of a pretrained diffusion model is kept fixed, a lightweight feedback controller $u(t,x;\xi)$ uses the observed values, their locations, and the task context to steer the reverse dynamics, and a final projection keeps the observed values exactly. We train the controller across tasks with the energy score, a strictly proper objective that can be estimated without bias from as few as two trajectories, and we formulate training as minimal-intervention stochastic control. At deployment the shared deterministic controller maps independent initial noises to independent samples in parallel, without test-time optimization.

The main contributions of this paper are as follows:
\begin{enumerate}
  \item \textbf{Failure of pointwise training.} We prove that the pointwise squared completion loss uniquely elicits the conditional mean and penalizes predictive variance (Proposition~\ref{prop:mse-collapse}), and on a branching process with an exactly known conditional law we show that the same architecture trained with squared loss places its samples \emph{between} the modes.
  \item \textbf{Distributional control objective.} We make the conditional law the training target for guiding a frozen prior, with an energy-score objective whose unique minimizer is the true conditional law \eqref{eq:risk-energy-identity} and which is estimated without bias from as few as two generated trajectories \eqref{eq:u-stat-score}, and we cast its training as minimal-intervention control.
  \item \textbf{Training and deployment guarantees.} We bound the excess energy distance of the regularized objective for every comparator (Theorem~\ref{thm:regularized}), show that Gaussian exploration preserves its minimizers (Proposition~\ref{prop:bridge}), and prove that the output law of the deployed sampler depends continuously on the actor (Theorem~\ref{thm:control-stability}).
  \item \textbf{Empirical evaluation.} On three real datasets, PACES with a controller of \ActorFracRange\% of the backbone parameters is best among the methods sharing the frozen prior in \TopMean{} metric cells, and replacing the squared error with the energy score alone lowers the continuous ranked probability score by \LossMeanGain\% on average. Systems with exact conditional laws validate the recovered law.
\end{enumerate}

\section{Related Work}

\paragraph{Time-series imputation.}
Point-estimation methods such as BRITS \citep{cao2018brits}, SAITS \citep{du2023saits}, and ImputeFormer \citep{nie2024imputeformer} do not define a calibrated joint conditional law. Diffusion models are well established for probabilistic imputation, including CSDI \citep{tashiro2021csdi}, SSSD \citep{alcaraz2022sssd}, PriSTI \citep{liu2023pristi}, MTSCI \citep{zhou2024mtsci}, SADI \citep{islam2025sadi}, FENCE \citep{mao2026fence}, and CaT-Diff \citep{xu2026catdiff}. NewImp \citep{chen2024newimp} deliberately suppresses sample diversity to improve point imputation, and single-step operator learning (SSOL) \citep{chen2025ssol} trades sampling steps for speed. We instead focus on the combination of a frozen prior, a small reusable controller conditioned on the observation operator, and a strictly proper terminal objective.

\paragraph{Reusable and foundation diffusion priors.}
TSDiff \citep{kollovieh2023tsdiff} reuses an unconditional prior through self-guidance at inference time, and TimeDiT \citep{cao2025timedit} supports multiple tasks through unified masking and editing without finetuning. These studies show that a prior can be reused, but neither learns an amortized guidance field with an objective that identifies the full conditional distribution. \citet{ye2025diffusionimputation} analyze \emph{conditional} diffusion transformers instead.

\paragraph{Proper scoring rules and distributional learning.}
Strictly proper scoring rules identify predictive distributions in expectation \citep{gneiting2007proper}. The energy score generalizes the continuous ranked probability score (CRPS) and is linked to the energy distance \citep{rizzo2016energy}, while variogram scores are more sensitive to some dependence errors \citep{scheuerer2015variogram}. Scoring rules have been used to train generative networks directly \citep{pacchiardi2024scoring} and, more recently, to learn coarse reverse transitions inside diffusion models \citep{debortoli2025distributional}. The latter approach retrains the reverse model, whereas PACES keeps the backbone frozen and scores only the terminal task-conditional completion law.

\paragraph{Controlled diffusion and continuous-time reinforcement learning.}
The probability-flow ODE gives a deterministic reverse-time representation \citep{song2021sde}. Inference-time conditioning includes DPS, DDRM, and replacement \citep{chung2023dps,kawar2022ddrm,lugmayr2022repaint}. Continuous-time actor--critic methods address controlled dynamics \citep{wang2020ctrl,jia2022policy}. For continuous-time linear--quadratic problems, related studies establish policy convergence and sublinear regret guarantees \citep{huang2025lqregret} and develop data-driven adaptive exploration with sublinear regret guarantees \citep{huang2026lqexploration}. ART learns a sampling clock \citep{huang2026art}, and TAPES allocates steps by terminal-report error \citep{huang2026tapes}. AID trains an offline controller for frozen image diffusion with a pointwise terminal loss \citep{aid2026}. CADA adds an offline controller to pretrained autoregressive diffusion for data assimilation \citep{cada2025}. PACES learns a reusable controller with a strictly proper terminal score and evaluates the conditional law against exact references.

\section{Problem Formulation}
\label{sec:setup}

\subsection{Tasks, Observations, Information Structure}
A task variable $A$ determines an observation operator $H_A\in\R^{r_A\times d}$; the main theory assumes exact observations $Y=H_AX^\dagger$. The deployable context is $\Xi=(A,H_A,Y,C)$, and the supervised tuple is $(\Xi,X^\dagger)$. At deployment the controller sees $\Xi$ but never the hidden $X^\dagger$. We assume throughout that, for almost every task $\xi$ under the law of $\Xi$, the operator $H_\xi$ has full row rank $r_\xi<d$, and we write $q_\xi:=d-r_\xi\ge1$ for the dimension of the missing subspace.

Selection masks are a special case of this setting. For example, a missing suffix corresponds to forecasting \citep{rasul2021timegrad}, a deleted interval to blackout completion, and irregular timestamp--channel pairs to asynchronous completion. For full-row-rank $H$ define $H^\dagger := H^\top(HH^\top)^{-1}$, $R_H:=H^\dagger H$, $P_H:=I_d-R_H$, the observation-consistent affine set $\A_\xi:=\{x: H_\xi x=y_\xi\}$, and the affine projection
\begin{equation}
  \Pi_\xi(x):=H_\xi^\dagger y_\xi+P_{H_\xi}x .
  \label{eq:affine-projection}
\end{equation}
Since $H_\xi\Pi_\xi(x)=y_\xi$ and the residual $x-\Pi_\xi(x)=H_\xi^\dagger(H_\xi x-y_\xi)$ lies in the row space of $H_\xi$, which is orthogonal to $\ker(H_\xi)$, the map $\Pi_\xi$ is the Euclidean orthogonal projection onto $\A_\xi$ and is therefore nonexpansive. Moreover, if $N_\xi\in\R^{d\times q_\xi}$ has orthonormal columns spanning $\ker(H_\xi)$, then $P_{H_\xi}=N_\xi N_\xi^\top$, so every $x\in\A_\xi$ has the unique representation $x=H_\xi^\dagger y_\xi+N_\xi z$ with $z=N_\xi^\top x$. The target law $\PP^\star_\xi$ in \eqref{eq:true-posterior} is supported on $\A_\xi$ and is equivalently described in nullspace coordinates as $\widetilde\PP^\star_\xi:=\Law(N_\xi^\top X^\dagger\mid\Xi=\xi)$ on $\R^{q_\xi}$.

\subsection{Frozen Prior and Task-Conditioned Steering}
A pretrained, frozen time-series diffusion model defines a reverse-time probability-flow ODE
\begin{equation}
  \dot X_t=b_0(t,X_t),\qquad X_0\sim\nu_0,\qquad t\in[0,T],
  \label{eq:base-ode}
\end{equation}
whose drift is obtained from the pretrained score \citep{song2021sde}; we treat $b_0$ as a black box. A deterministic feedback controller $u(t,x;\xi)$ induces
\begin{equation}
  \dot X^u_t=b_0(t,X^u_t)+u(t,X^u_t;\xi),\qquad X^u_0\sim\nu_0,
  \label{eq:controlled-ode}
\end{equation}
the projected completion $\widehat X^u_\xi:=\Pi_\xi(X^u_T)$, and the induced conditional law $\Q^u_\xi:=\Law(\widehat X^u_\xi\mid\Xi=\xi)$. We assume throughout that $b_0$ is measurable in $t$ and globally Lipschitz in $x$ uniformly over $t$, with linear growth, that every admissible controller $u\in\U$ is measurable and globally Lipschitz in $x$ uniformly in $(t,\xi)$, and that \eqref{eq:controlled-ode} has a unique solution with the finite moments used below. So that large missing regions do not dominate merely because of their dimension, we use the normalized task distance $d_\xi(x,x'):=\|P_{H_\xi}(x-x')\|_2/\sqrt{q_\xi}$, which for $x,x'\in\A_\xi$ equals $\|x-x'\|_2/\sqrt{q_\xi}$ and is independent of the nullspace basis.

\begin{figure}[t]
\centering
\includegraphics[width=\columnwidth]{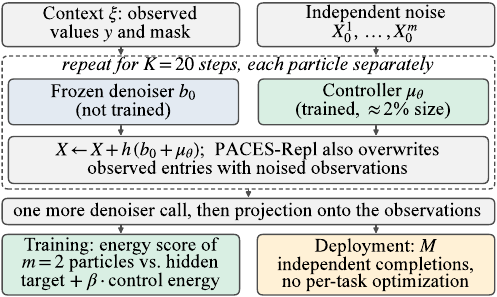}
\caption{Workflow of PACES. The pretrained denoiser is kept frozen, and only the controller is trained offline through the same $K$-step sampler that is used at deployment. The hidden targets enter the training loss only.}
\label{fig:schematic}
\end{figure}

We discretize \eqref{eq:controlled-ode} with $K$ Euler steps and use two variants, which Figure~\ref{fig:schematic} summarizes. \textbf{PACES-Prior} steers the unconditional prior with the controller alone, whereas \textbf{PACES-Repl} also overwrites the observed coordinates with forward-noised observations at every step \citep{lugmayr2022repaint}. In both variants we draw the noise independently of $X^\dagger$ given $\Xi$, since the deployed generator has no access to the hidden target. The next two sections use the sampler only through its output law and this conditional independence, so they apply equally to the discrete samplers that we run.

\section{Pointwise Reconstruction Collapses the Conditional Law}
\label{sec:collapse}

Fix a context $\xi$, and let $Z\sim Q_\xi$ be a generated completion with $Q_\xi(\A_\xi)=1$ that is conditionally independent of the hidden target $X^\dagger$ given $\Xi=\xi$. We assume finite second moments, take all expectations in this section conditionally on $\Xi=\xi$, and write $\widetilde X=N_\xi^\top X^\dagger$, $\widetilde Z=N_\xi^\top Z$, and $m_\xi=\E[\widetilde X]$. Since $Z$ and $X^\dagger$ both lie in $\A_\xi$, we have $q_\xi\,d_\xi(Z,X^\dagger)^2=\|(\widetilde Z-m_\xi)-(\widetilde X-m_\xi)\|^2$, and the cross term of this square has zero expectation because $\widetilde Z$ and $\widetilde X$ are independent and $\widetilde X-m_\xi$ is centered. Splitting $\E\|\widetilde Z-m_\xi\|^2$ into the squared bias and the variance, we obtain
\begin{multline}
  \E\big[d_\xi(Z,X^\dagger)^2\big]
  =\frac{1}{q_\xi}\Big(\tr\Cov(\widetilde X)\\
  +\big\|\E[\widetilde Z]-m_\xi\big\|^2
  +\tr\Cov(\widetilde Z)\Big).
  \label{eq:mse-decomp}
\end{multline}
The first term does not depend on the generator, and the other two are nonnegative and vanish together if and only if $\widetilde Z=m_\xi$ almost surely, which proves the following result.

\begin{proposition}[Squared loss elicits the conditional mean]
\label{prop:mse-collapse}
Over all conditional output laws on $\A_\xi$ with finite second moment, the unique minimizer of the mean squared error (MSE) in \eqref{eq:mse-decomp} is the point mass $Q^{\mathrm{MSE}}_\xi=\delta_{\bar x_\xi}$ at the conditional mean $\bar x_\xi:=\E[X^\dagger\mid\Xi=\xi]\in\A_\xi$.
\end{proposition}

In particular, an independent draw from the true conditional law attains $\tfrac{2}{q_\xi}\tr\Cov(\widetilde X)$ in \eqref{eq:mse-decomp}, whereas the deterministic conditional mean attains $\tfrac{1}{q_\xi}\tr\Cov(\widetilde X)$. In other words, unless the conditional law is degenerate, matching the posterior exactly incurs a strictly greater pointwise MSE than collapsing to its mean. We note that this conclusion concerns terminal, target-independent latent sampling. It does \emph{not} apply to denoising, score-matching, or flow-matching objectives, in which the noisy input is constructed from the target itself. Within an invertible-flow family the Dirac optimum may not be attainable, but every feasible reduction of the output covariance at a fixed mean still strictly lowers the MSE risk. This is the pressure toward collapse that our experiments confirm for amortized guidance.

\section{Proper-Score Amortized Guidance}
\label{sec:proper}

\subsection{A Strictly Proper Conditional-Law Objective}
Fix $\rho\in(0,2)$. For laws $P$ and $Q$ supported on $\A_\xi$ with finite $\rho$-moments, let $\ED_{\rho,\xi}(P,Q):=2\E d_\xi(X,Z)^\rho-\E d_\xi(X,X')^\rho-\E d_\xi(Z,Z')^\rho$ denote the task-dependent energy distance, where $X,X'\sim P$ and $Z,Z'\sim Q$ are independent. We define the conditional energy score
\begin{equation}
  S_{\rho,\xi}(Q,x):=\E\,d_\xi(Z,x)^\rho-\tfrac12\,\E\,d_\xi(Z,Z')^\rho
  \label{eq:conditional-es}
\end{equation}
and its risk $\risk_{\rho,\xi}(Q):=\E_{X\sim\PP^\star_\xi}S_{\rho,\xi}(Q,X)$. Let $P=\PP^\star_\xi$. By definition, $\risk_{\rho,\xi}(Q)=\E d_\xi(X,Z)^\rho-\tfrac12\E d_\xi(Z,Z')^\rho$, and the choice $Q=P$ gives $\risk_{\rho,\xi}(P)=\tfrac12\E d_\xi(X,X')^\rho$. Subtracting the two expressions, we obtain
\begin{equation}
  \risk_{\rho,\xi}(Q)-\risk_{\rho,\xi}(P)
  =\tfrac12\,\ED_{\rho,\xi}(P,Q)\;\ge\;0,
  \label{eq:risk-energy-identity}
\end{equation}
with equality if and only if $P=Q$, so that $\PP^\star_\xi$ is the unique minimizer of the risk. The inequality and its equality case are the classical strict propriety of the energy score \citep{gneiting2007proper,rizzo2016energy}, which applies here because $d_\xi$ is a multiple of the Euclidean distance between the nullspace coordinates $N_\xi^\top x$.

Averaging over tasks, the risk $\risk_\rho(u):=\E_\Xi[\risk_{\rho,\Xi}(\Q^u_\Xi)]$ exceeds the minimum achievable risk $\risk^\star_\rho:=\E_\Xi[\risk_{\rho,\Xi}(\PP^\star_\Xi)]$ by $\tfrac12\E_\Xi\,\ED_{\rho,\Xi}(\PP^\star_\Xi,\Q^u_\Xi)$, so the excess risk vanishes if and only if $\Q^u_\Xi=\PP^\star_\Xi$ almost surely.

\subsection{Minimal-Intervention Control}
We want the frozen backbone to supply most of the generative prior, so we limit the expected control energy $\cost(u):=\E_{\Xi,X_0}\!\int_0^T\tfrac12\|u(t,X^u_t;\Xi)\|^2\dd t$ and consider the constrained problem of minimizing $\risk_\rho(u)$ over $u\in\U$ subject to $\cost(u)\le B$. In practice we optimize its Lagrangian $J_\beta(u):=\risk_\rho(u)+\beta\,\cost(u)$ with $\beta>0$, up to an optimization error $\delta$. Since the cost is nonnegative, a $\delta$-optimal $\widehat u$ for $J_\beta$ over $\U$ satisfies $\risk_\rho(\widehat u)\le J_\beta(\widehat u)\le J_\beta(u_0)+\delta$ for every comparator $u_0\in\U$. Subtracting $\risk^\star_\rho$ and applying the excess-risk identity above to $\widehat u$, we obtain the following bound.

\begin{theorem}[Regularized excess energy distance]
\label{thm:regularized}
Let $\widehat u$ be $\delta$-optimal for $J_\beta$ over $\U$. Then for every comparator $u_0\in\U$,
\begin{equation}
  \E_\Xi\,\ED_{\rho,\Xi}\big(\PP^\star_\Xi,\Q^{\widehat u}_\Xi\big)
  \le 2\big(\risk_\rho(u_0)-\risk^\star_\rho\big)
  + 2\beta\,\cost(u_0) + 2\delta,
\end{equation}
and under exact realizability by $u_0$ the first term vanishes, leaving
$2\beta\,\cost(u_0)+2\delta$.
\end{theorem}

Theorem~\ref{thm:regularized} concerns the Lagrangian objective that we optimize, and the remaining law error comes from comparator approximation, the penalty $\beta$, and optimization error. The bound holds for every comparator and thus requires no realizability assumption, and Theorem~\ref{thm:control-stability} bounds the change in the $\rho=1$ risk linearly in the actor approximation error. Since the derivation uses only the output law and the nonnegativity of the cost, the same bound holds for the discrete sampler with the discrete control energy, and it increases by $4\eps$ if the training objective is uniformly within $\eps$ of $J_\beta$.

\subsection{An Unbiased Finite-Ensemble Estimator}
During training, we draw $m\ge2$ independent initial noises, run the same controller to obtain $Z_i=\Pi_\xi(X^i_T)$, and score the ensemble against the supervised target $x^\dagger$ with a pairwise U-statistic \citep{hoeffding1948ustat}
\begin{multline}
  \widehat S_{\rho,m}(Z_{1:m},x^\dagger;\xi)
  :=\frac1m\sum_{i=1}^m d_\xi(Z_i,x^\dagger)^\rho\\
  -\frac{1}{m(m-1)}\sum_{i<j} d_\xi(Z_i,Z_j)^\rho .
  \label{eq:u-stat-score}
\end{multline}
Conditionally on $(\xi,x^\dagger)$, the completions $Z_{1:m}$ are independent draws from $Q=\Q^u_\xi$, so each summand of the first term has expectation $\E d_\xi(Z,x^\dagger)^\rho$ and each of the $m(m-1)/2$ pairs in the second has expectation $\E d_\xi(Z,Z')^\rho$. Hence $\E[\widehat S_{\rho,m}]=S_{\rho,\xi}(Q,x^\dagger)$ for every $m\ge2$, and the ensemble size $m$ controls the variance of the estimator and not its target. Moreover, when the powered distances $d_\xi^\rho$ are bounded by $B_\xi$, replacing one completion changes $\widehat S_{\rho,m}$ by at most $2B_\xi/m$, so McDiarmid's inequality bounds the probability of a deviation larger than $\eps$ from the mean by $2\exp(-m\eps^2/2B_\xi^2)$.

For $m=2$ the estimator reads $\tfrac12 d_\xi(Z_1,x^\dagger)^\rho+\tfrac12 d_\xi(Z_2,x^\dagger)^\rho-\tfrac12 d_\xi(Z_1,Z_2)^\rho$, which combines an attraction of each sample to the target with a repulsion between the samples that prevents variance collapse. We use $\rho=1$, for which the score is strictly proper, has the units of the data, and is Lipschitz. At $\rho=2$ strict propriety is lost, and the criterion identifies only the mean.

\section{Finite-Ensemble Control Structure}
\label{sec:ensemble-control}

\paragraph{Product-state control and symmetry.}
Since the finite-particle score couples the terminal samples, the $m$ trajectories form a product-state control problem over $\bm x=(x_1,\ldots,x_m)$, in which particle $i$ follows $\dot X^i_t=b_0(t,X^i_t)+u_i(t,\bm X_t;\xi)$, the terminal cost is the expected score $\widehat S_{1,m}$ of the projected particles $\Pi_\xi(x_i)$ against $X^\dagger$ given $\Xi=\xi$, and the running cost is $\tfrac{\beta}{2m}\sum_i\|u_i\|^2$. Where its value function $V_m$ is differentiable, it satisfies a Hamilton--Jacobi--Bellman (HJB) equation in which $u_i$ enters only through the strictly convex expression $\nabla_{x_i}V_m^\top u_i+\tfrac{\beta}{2m}\|u_i\|^2$, whose unique minimizer is the centralized optimum
\begin{equation}
  u_i^\star(t,\bm x;\xi)=-\frac{m}{\beta}\,\nabla_{x_i}V_m(t,\bm x;\xi).
  \label{eq:centralized-optimum}
\end{equation}
Since the terminal score, the dynamics, and the running cost are invariant under particle permutations, $V_m$ is permutation invariant and this optimum is permutation equivariant. However, a centralized optimum may let one particle's action depend on all others, so that the marginal law at deployment would depend on the ensemble size. PACES therefore restricts the control to the shared decentralized actor $u_i(t,\bm x;\xi)=\mu(t,x_i;\xi)$, which yields independent samples whose law does not depend on the ensemble size.

\paragraph{Mean-policy bridge.}
We next show that randomizing the actor with a Gaussian exploration policy does not change the minimizers. For a deterministic shared actor $\mu$ in an arbitrary class $\mathcal M$, let $J_{m,\beta}(\mu;t)$ be the coupled terminal-score objective plus the quadratic running cost from time $t$, and for $\lambda>0$ let $J^{(\lambda)}_{m,\beta}(\pi;t)$ be its relaxation for a stochastic policy $\pi$, in which the state follows the policy mean, the running cost $\tfrac{\beta}{2}\|a\|^2$ is averaged over the actions $a\sim\pi$, and the constant $\lambda T$ is subtracted. For the Gaussian policy $\pi^{(\lambda)}_\mu=\mathcal N(\mu,\tfrac{2\lambda}{\beta d}I_d)$ we have $\E\,\tfrac{\beta}{2}\|a\|^2=\tfrac{\beta}{2}\|\mu\|^2+\lambda$, so the running cost accumulated on $[t,T]$ increases by exactly $\lambda(T-t)$, which proves the following result.

\begin{proposition}[Optimizer-preserving mean-policy bridge]
\label{prop:bridge}
For every class $\mathcal M$, every $\mu\in\mathcal M$, and every time $t$,
\begin{equation}
  J^{(\lambda)}_{m,\beta}(\pi^{(\lambda)}_\mu;t)=J_{m,\beta}(\mu;t)-\lambda t,
  \label{eq:bridge}
\end{equation}
so the deterministic and relaxed problems have identical minimizers over $\mathcal M$, despite the nonseparable terminal score.
\end{proposition}

\paragraph{Sampled actions on a finite grid.}
If exploratory actions $A^i_k=\mu(t_k,X^i_k;\xi)+\eps^i_k$ with $\eps^i_k\sim\mathcal N(0,\tfrac{2\lambda}{\beta d}I_d)$ are instead inserted into an Euler solver with steps $h_k=t_{k+1}-t_k\le h_{\max}$, the sampled and mean dynamics no longer coincide. Suppose that $F_\mu=b_0+\mu$ is $L$-Lipschitz in $x$ uniformly over actors, tasks, and time, and that all actors in $\mathcal M$ satisfy $\|\mu\|\le M_\mu$ and are $L_\mu$-Lipschitz in $x$. We start the sampled-action grid $\bm X$ and the mean-action grid $\overline{\bm X}$ from the same state. Since the noise is centered and independent of the past with $\E\|\eps^i_k\|^2=2\lambda/\beta$, each step amplifies their mean-square gap by at most $(1+Lh_k)^2$ and adds $\tfrac{2\lambda}{\beta}h_k^2$ to it, so that $\E\|\bm X_k-\overline{\bm X}_k\|_m^2\le\tfrac{2\lambda}{\beta}e^{2LT}Th_{\max}$ for every $k$, where $\|\bm z\|_m^2:=m^{-1}\sum_i\|z_i\|^2$. Since the terminal score is $2$-Lipschitz and the running cost is $\beta M_\mu L_\mu$-Lipschitz in $\|\cdot\|_m$, the sampled-action objective, centered by $\lambda T$ as above, differs from the mean-action objective by at most 
\begin{equation}
  \eps_h:=e^{LT}\big(2+\beta M_\mu L_\mu T\big)\sqrt{2\lambda Th_{\max}/\beta},
  \label{eq:objective-gap}
\end{equation}
so every $\delta$-optimal sampled-action actor is $(\delta+2\eps_h)$-optimal for the mean objective. Optional training with sampled actions thus differs from mean-action training by $O(\sqrt{\lambda h_{\max}/\beta})$, and our experiments train and deploy with mean actions.

\section{Stability of the Deployed Sampler}
\label{sec:control}
We now connect the theory with the sampler that we actually run, and we show that its output depends continuously on the shared actor $\mu$. The deployed update is $X_{k+1}=\mathcal O_{k,\xi,\omega_k}\big(X_k+h_k F_\mu(t_k,X_k;\xi)\big)$, where $F_\mu=b_0+\mu$ is $L$-Lipschitz and $\mathcal O_{k,\xi,\omega_k}$ overwrites the observed coordinates with forward-noised observations using the randomness $\omega_k$. If two actors $\mu$ and $\nu$ start from the same state and share the same $\omega_k$, the overwrite replaces the observed coordinates of both states by the same values and is therefore nonexpansive, so the difference $\Delta_k=X^\mu_k-X^\nu_k$ satisfies $\|\Delta_{k+1}\|\le(1+Lh_k)\|\Delta_k\|+h_k\|(\mu-\nu)(t_k,X^\nu_k;\xi)\|$. Iterating from $\Delta_0=0$ with $\prod_k(1+Lh_k)\le e^{LT}$, with or without the overwrite, gives \eqref{eq:discrete-stability} below, and Gr\"onwall's inequality gives its continuous-time counterpart \eqref{eq:continuous-stability}.

\begin{theorem}[Control-to-law stability]
\label{thm:control-stability}
Let $F_\mu=b_0+\mu$ be $L$-Lipschitz. With shared initial and replacement noises, the deployed samplers of PACES-Repl and PACES-Prior under actors $\mu$ and $\nu$ satisfy
\begin{equation}
  \|X^{\mu}_K-X^{\nu}_K\|
  \le e^{LT}\sum_{k<K} h_k\,\big\|(\mu-\nu)(t_k,X^{\nu}_k;\xi)\big\| .
  \label{eq:discrete-stability}
\end{equation}
Moreover, for controllers $u,v$ of \eqref{eq:controlled-ode} with $b_0+u$ $L$-Lipschitz, we have $|\risk_{1,\xi}(\Q^u_\xi)-\risk_{1,\xi}(\Q^v_\xi)|\le2\W_1(\Q^u_\xi,\Q^v_\xi)$ for the Euclidean 1-Wasserstein distance $\W_1$, and
\begin{equation}
  \W_1(\Q^u_\xi,\Q^v_\xi)
  \le e^{LT}\,\E\!\int_0^T\|(u-v)(t,X^v_t;\xi)\|\dd t.
  \label{eq:continuous-stability}
\end{equation}
\end{theorem}

The risk bound follows from the triangle inequality for $d_\xi$ and $d_\xi(x,x')\le\|x-x'\|$. Since the deployed sampler ends with one more call of the frozen denoiser, \eqref{eq:discrete-stability} holds for its outputs up to the Lipschitz constant of that call. Actor error therefore perturbs the proper-score risk only continuously, and our experiments with exact conditional laws measure the law error that a compact controller attains.

\section{Algorithm}
\label{sec:algorithm}

\paragraph{Actor.}
The actor $\mu_\phi(t,x;\xi)$ receives the lifted observation $H^\dagger y$, the mask, and the diffusion time through feature-wise linear modulation (FiLM), and it has six residual dilated temporal-convolution blocks of width 48 (synthetic) or 24 (real). On METR-LA traffic, validation selects a dual-axis variant with self-attention across channels. The real-data actors have \ActorParamsRange{} parameters (\ActorFracRange\% of the backbone), and a zero-initialized output layer makes training start from the unguided prior.

\paragraph{Optimization.}
Since \eqref{eq:u-stat-score} and the Euler solver are differentiable almost everywhere, we backpropagate through all $K$ solver steps with the backbone frozen, and the initial and replacement noises are independent across particles, as the unbiasedness of \eqref{eq:u-stat-score} requires.

\paragraph{Reference dynamics and PACES-Repl.}
The identification result concerns the conditional law induced by the controller and needs no unconditional reference process. We deploy PACES-Repl on real data, so that replacement provides cheap conditioning on the observed values and the controller provides a distributional correction. PACES-Prior isolates the contribution of the controller and is used in the synthetic studies.

\paragraph{Deployment.}
Given a new context $\xi$, we draw $M_{\mathrm{test}}$ independent initial noises, apply the $K$ updates of the frozen reference and the actor (with the overwrite for PACES-Repl), call the frozen denoiser once more, and return the projection $\Pi_\xi$ of each result. The samples are independent and parallel, with no per-instance optimization or backbone finetuning. The cost per sample is $(K{+}1)C_b+KC_a$, where $C_b$ and $C_a$ are the costs of one backbone and one actor call, and training adds an $O(m^2d)$ terminal pairwise term that is negligible for small $m$.

\section{Experiments}
\label{sec:experiments}

On real data, each training task removes one contiguous block covering a fraction $R\sim\mathrm{Unif}(0.20,0.30)$ of the window, at a uniformly sampled valid start. The test bands B20/B30/B40/B50 are centered at $20/30/40/50\%$, with the realized fraction within $\pm5$ percentage points, so B20 and B30 overlap the training range whereas B40 and B50 test longer blocks. Controller settings are chosen on validation data only and shared by all learned variants of a dataset, which gives \CfgChoiceList. We report \textbf{Air Quality}, \textbf{Household}, and \textbf{METR-LA}, and two synthetic systems with exact conditional laws.

The matched methods share the prior and $K=20$: prior+projection, replacement \citep{lugmayr2022repaint}, tuned DPS \citep{chung2023dps}, AID-MSE (the same actor trained pointwise, under both conditionings), PACES-Prior, and PACES-Repl. Every learned controller is trained with three seeds, and we report the seed means. The official CSDI implementation \citep{tashiro2021csdi}, trained per dataset, and SADI \citep{islam2025sadi}, FENCE \citep{mao2026fence}, and SSOL \citep{chen2025ssol}, on the datasets where a fit is available, serve as unranked external references. Table~\ref{tab:real} reports hidden-region CRPS, energy score (ES), variogram score (VS), and weighted interval score (WIS) \citep{bracher2021wis}, and Figure~\ref{fig:rank} and the extended version report calibration, including coverage error (CovErr). We use $M=200$ samples on at most 200 instances.

\subsection{Real Benchmarks}

We use Beijing air quality (36 variables, 36 hourly points) \citep{yi2016stmvl}, household power (seven variables, 48 hourly points) \citep{hebrail2006household}, and METR-LA traffic speed (64 sensors, 24 15-minute intervals) \citep{li2018dcrnn}. We split the data chronologically before masking and fit normalization on the training split only. Since artificial blocks require ground truth, all methods, including the external references, share the same test blocks. The backbones have about 1.7M parameters.

In Table~\ref{tab:real}, ``Prior+proj.'' is the frozen prior followed by projection, and ``AID-MSE-Prior'' and ``AID-MSE-Repl'' are the same actor trained with pointwise mean squared error under the two conditionings. Boldface is set before rounding.

\begin{table*}[t]
\centering
\small
\setlength{\tabcolsep}{2.6pt}
\begin{tabular}{@{}lcccccccccccccccc@{}}
\toprule
 & \multicolumn{4}{c}{B20} & \multicolumn{4}{c}{B30} & \multicolumn{4}{c}{B40} & \multicolumn{4}{c}{B50} \\
\cmidrule(lr){2-5}\cmidrule(lr){6-9}\cmidrule(lr){10-13}\cmidrule(lr){14-17}
Method & CRPS & ES & VS & WIS & CRPS & ES & VS & WIS & CRPS & ES & VS & WIS & CRPS & ES & VS & WIS \\
\midrule
\multicolumn{17}{@{}l}{\emph{Air Quality}} \\
Prior+proj. & .518 & .584 & .107 & .353 & .495 & .565 & .105 & .334 & .498 & .570 & .108 & .338 & .507 & .588 & .117 & .345 \\
Replacement & .287 & .350 & .081 & .200 & .330 & .399 & .086 & .227 & .361 & .433 & .094 & .248 & .402 & .482 & .105 & .275 \\
DPS & .259 & .323 & .081 & .185 & .281 & .349 & .082 & .200 & .285 & .356 & .089 & .201 & .302 & .379 & .093 & .211 \\
\emph{CSDI} & .196 & .258 & .063 & .145 & .264 & .337 & .078 & .196 & .299 & .375 & .088 & .221 & .363 & .450 & .103 & .275 \\
\addlinespace[2pt]
AID-MSE-Prior & .223 & .288 & .079 & .173 & .258 & .330 & .087 & .205 & .268 & .343 & .094 & .213 & .323 & .411 & .106 & .261 \\
AID-MSE-Repl & .208 & .273 & .075 & .164 & .250 & .323 & .084 & .202 & .260 & .335 & .092 & .210 & .316 & .407 & .106 & .261 \\
PACES-Prior & .212 & .273 & .074 & .150 & .233 & .301 & .078 & .166 & .239 & .309 & .082 & .168 & .292 & .372 & .092 & .204 \\
\textbf{PACES-Repl} & \textbf{.191} & \textbf{.251} & \textbf{.067} & \textbf{.135} & \textbf{.217} & \textbf{.286} & \textbf{.074} & \textbf{.154} & \textbf{.228} & \textbf{.297} & \textbf{.078} & \textbf{.160} & \textbf{.277} & \textbf{.359} & \textbf{.089} & \textbf{.192} \\
\midrule
\multicolumn{17}{@{}l}{\emph{Household}} \\
Prior+proj. & .407 & .598 & .174 & .285 & .394 & .588 & .168 & .275 & .400 & .602 & .176 & .281 & .395 & .597 & .174 & .277 \\
Replacement & .349 & .530 & .158 & .243 & .345 & .531 & .155 & .241 & .357 & .554 & .165 & .250 & .358 & .557 & .164 & .250 \\
DPS & .351 & .586 & .241 & .285 & .346 & .593 & .219 & .273 & .351 & .606 & .211 & .267 & .348 & .612 & .204 & .260 \\
\emph{CSDI} & .353 & .537 & .159 & .254 & .348 & .537 & .158 & .251 & .359 & .562 & .168 & .260 & .362 & .568 & .170 & .262 \\
\emph{SADI} & .322 & .499 & .147 & .223 & .324 & .508 & .148 & .227 & .332 & .526 & .156 & .231 & .333 & .528 & .156 & .231 \\
\emph{SSOL} & .429 & .575 & .185 & .317 & .419 & .563 & .181 & .307 & .423 & .578 & .187 & .309 & .419 & .573 & .186 & .304 \\
\addlinespace[2pt]
AID-MSE-Prior & .434 & .627 & .206 & .387 & .437 & .631 & .212 & .393 & .446 & .660 & .225 & .401 & .451 & .672 & .231 & .407 \\
AID-MSE-Repl & .440 & .633 & .210 & .400 & .439 & .633 & .211 & .400 & .452 & .663 & .223 & .411 & .463 & .674 & .227 & .419 \\
PACES-Prior & .344 & .521 & .154 & .239 & .340 & .522 & .153 & .238 & .347 & .540 & .161 & .242 & .350 & .545 & .162 & .244 \\
\textbf{PACES-Repl} & \textbf{.330} & \textbf{.507} & \textbf{.150} & \textbf{.230} & \textbf{.332} & \textbf{.514} & \textbf{.150} & \textbf{.233} & \textbf{.340} & \textbf{.533} & \textbf{.159} & \textbf{.238} & \textbf{.343} & \textbf{.540} & \textbf{.160} & \textbf{.240} \\
\midrule
\multicolumn{17}{@{}l}{\emph{METR-LA}} \\
Prior+proj. & .497 & .709 & .221 & .358 & .488 & .708 & .222 & .353 & .478 & .700 & .219 & .345 & .496 & .725 & .230 & .358 \\
Replacement & .307 & .496 & .146 & .216 & .343 & .550 & .170 & .243 & .364 & .578 & .182 & .261 & .408 & .635 & .204 & .292 \\
DPS & .258 & .428 & .119 & .182 & .266 & .447 & .126 & .187 & .281 & .472 & .135 & .198 & .309 & .513 & .149 & .217 \\
\emph{CSDI} & .215 & .378 & .097 & .153 & .241 & .426 & .115 & .171 & .270 & .469 & .133 & .193 & .317 & .539 & .158 & .228 \\
\emph{FENCE} & .227 & .400 & .105 & .161 & .252 & .442 & .122 & .180 & .285 & .495 & .142 & .205 & .334 & .564 & .170 & .243 \\
\addlinespace[2pt]
AID-MSE-Prior & .253 & .428 & .109 & .203 & .269 & .469 & .125 & .219 & .305 & .530 & .151 & .254 & .365 & .628 & .191 & .310 \\
AID-MSE-Repl & .250 & .431 & .108 & .208 & .264 & .466 & .122 & .218 & .297 & .517 & .143 & .247 & .349 & .600 & .176 & .292 \\
PACES-Prior & .242 & .398 & .108 & .173 & .249 & .418 & .115 & .178 & .272 & .454 & .130 & .195 & .321 & .527 & .155 & .230 \\
\textbf{PACES-Repl} & \textbf{.222} & \textbf{.374} & \textbf{.099} & \textbf{.157} & \textbf{.232} & \textbf{.398} & \textbf{.107} & \textbf{.165} & \textbf{.255} & \textbf{.433} & \textbf{.120} & \textbf{.181} & \textbf{.296} & \textbf{.496} & \textbf{.142} & \textbf{.210} \\
\bottomrule
\end{tabular}
\caption{Hidden-region CRPS, ES, VS, and WIS on the three datasets for block severities B20--B50, where B40 and B50 lie beyond the training range. Lower is better. Learned controllers are averaged over three seeds, and boldface marks the best matched method. Rows in italics are retrained references (training seeds: \MinRefSeeds), which are not included in this ranking.}
\label{tab:real}
\end{table*}

\begin{figure}[t]
\centering
\includegraphics[width=\columnwidth]{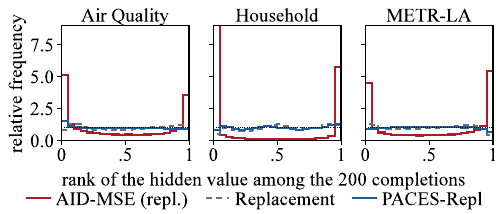}
\caption{Rank of the hidden value among the 200 completions on B30, pooled over hidden entries. Calibration implies uniform ranks \citep{hamill2001rank}. AID-MSE places \RankOuterMSEAir\% (Air Quality) and \RankOuterMSEHouse\% (Household, bar clipped) of the hidden values in the two outermost of 20 bins, compared with 10\% under calibration, while PACES-Repl places \RankOuterCAPSAir\% and \RankOuterCAPSHouse\%.}
\label{fig:rank}
\end{figure}

\paragraph{Block-severity results.}
PACES-Repl improves the CRPS of replacement in all 12 cells, by \GainReplAir\% on Air Quality, \GainReplMetr\% on METR-LA, and \GainReplHouse\% on Household, and it has the best value among the matched methods in \TopMean{} metric cells. Under a sign-permutation test over temporal blocks of test windows with Holm correction \citep{holm1979multiple}, it is reliably better than each other matched method in \TopReliable{} cells and never reliably worse. The gain comes from the loss, since with the actor, the conditioning, and the training budget held fixed, replacing the squared error with the energy score lowers CRPS in \LossWinsCRPS{} cells, by \LossMeanGain\% on average. Figure~\ref{fig:rank} shows on real data the collapse predicted by Proposition~\ref{prop:mse-collapse}, as the completions of AID-MSE are too concentrated to contain the hidden value. Accordingly, the coverage error of AID-MSE is \CovRangeMSE, whereas that of PACES-Repl is at most \MinCovMaxCAPSRepl, which lies within the range \CovRangeRepl{} of replacement and is below that of CSDI in \MinCovBelowCSDI{} cells. Among the retrained references, PACES-Repl has lower CRPS than CSDI in \ExtCSDIWinsTotal{} cells and than FENCE and SSOL in all bands, and on Household it closes \ExtSADIHouseClosed\% of the gap between replacement and SADI. The extended version reports all values.

\paragraph{Sampling-time comparison.}
With the Air Quality timing setup at $M=200$, PACES-Repl takes \CostCAPSAir{} seconds per task and the official CSDI \CostCSDIAirFifty{} seconds, about \CostRatioNative{} times longer, or \CostRatioEqualSteps{} times with the same $20$ steps. Training a controller on the frozen prior takes \CostCtrlTrain{} per dataset, whereas one SADI fit takes \CostSADITrainHours{} hours. These implementation-specific timings compare cost, whereas Table~\ref{tab:real} compares accuracy.

\subsection{Controlled Analysis with Exact Conditional Laws}

\paragraph{Bimodal branching process.}
Given a prefix, the exact conditional law is a balanced mixture of two regimes, so its mean is an implausible trajectory between them. AID-MSE collapses on \BrMSECollapse\% of tasks (energy distance \BrMSEED), whereas PACES-Repl and PACES-Prior do not collapse and attain distances \BrCAPSReplED{} and \BrCAPSPriorED. When part of the future is revealed, replacement and DPS hardly respond to the evidence (mode-mass mean absolute error (MAE) \RevFreeMass), AID-MSE responds in a step-like manner (Brier \RevMSEBrier), and PACES-Prior follows the regime weights (Brier \RevCAPSPriorEightBrier{} at $m=8$, and \RevCAPSReplBrier{} for PACES-Repl). For noiseless reveals, PACES-Repl attains distance \RevExactCAPSReplED, against \RevExactReplED{} for replacement and \RevExactDPSED{} for DPS.

\paragraph{Linear-Gaussian state-space model.}
With a contiguous $25\%$ block, exact Gaussian conditioning gives the oracle. With three seeds per learned method, PACES-Repl has the smallest Gaussian-moment 2-Wasserstein distance among non-oracle methods, \LgSCAPSReplWQThirtyTwo{} against \LgSCAPSPriorWQThirtyTwo{} for PACES-Prior, \LgSDPSWQThirtyTwo{} for DPS, and \LgSReplWQThirtyTwo{} for replacement, with CovErr \LgSCAPSReplCovQThirtyTwo. AID-MSE recovers the conditional mean about as accurately (normalized mean error \LgSMSEReplMeanQThirtyTwo{} versus \LgSCAPSReplMeanQThirtyTwo), but its CovErr of \LgSMSEReplCovQThirtyTwo{} shows severe miscalibration.

\subsection{Ablations and Theory Validation}
\paragraph{The repulsion term is essential.}
Without the repulsion term, \eqref{eq:u-stat-score} is no longer a proper score. On prefix tasks, the energy distance then rises from \AblFullED{} to \AblNoRepED{} and CovErr from \AblFullCov{} to \AblNoRepCov. With a revealed segment, the mode-mass error is only \AblNoRepRevMass{} while CovErr is \AblNoRepRevCov, so matching the evidence alone does not ensure calibration.

\paragraph{Ensemble size and control budget.}
With $m=2$ the energy distance is \AblMTwoRange{} across seeds, and $m=8$ gives \AblMEightED, consistent with variance reduction. On the Gaussian system with three seeds, the distance of PACES-Prior is \LgSBetaLowWRange{} for $\beta=10^{-4}$, \LgSBetaDefaultWRange{} for the default $10^{-3}$, and \LgSBetaHighWRange{} for $10^{-2}$, in line with the role of $\beta$ in Theorem~\ref{thm:regularized}.

\paragraph{Solver and task transfer.}
The actor trained with $K=20$ attains distances \AblKTransfer{} when sampled with $K=10/20/50$ steps. On Air Quality B40, beyond the training severities, PACES-Repl improves CRPS by \MinAirFortyOverRepl\% over replacement and \MinAirFortyOverDPS\% over DPS.

\section{Limitations}
PACES reuses a frozen prior and does not repair a poor one, so it relies on the prior to place mass on the relevant trajectories. Our backbones are small, the windows are short, and we train one controller per dataset. The B40/B50 bands test longer blocks and not transfer to arbitrary masks. The unbiased estimator with $m=2$ varies across seeds, and PACES-Repl may inherit calibration error from replacement. Since finite-sample energy scores may miss dependence errors in high dimension, we also report variogram and calibration metrics. Finally, our theory assumes exact observations, so noisy data require a likelihood-aware formulation, and completion under missing-not-at-random (MNAR) mechanisms is not identifiable without further assumptions.

\section{Conclusion}
We have proposed PACES, which learns a reusable controller for a frozen diffusion prior and targets the law of plausible trajectories by replacing pointwise terminal supervision with a strictly proper objective that is estimated without bias from as few as two trajectories. Our theory connects training with the deployed sampler, and exact-law experiments show that pointwise training collapses whereas PACES recovers both branching modes. On three real benchmarks with three training seeds, PACES-Repl, whose controller has \ActorFracRange\% of the backbone parameters, improves on replacement in 12/12 CRPS cells and is best among matched methods in \TopMean{} score cells, including for blocks longer than those seen in training. Changing only the loss from squared error to the energy score lowers CRPS in \LossWinsCRPS{} matched comparisons, by \LossMeanGain\% on average. On Air Quality at $M{=}200$, the retrained CSDI needs about \CostRatioNative{} times the sampling time of PACES-Repl (\CostRatioEqualSteps{} times at equal steps). PACES thus offers a principled middle ground between training-free guidance and conditional retraining.

\section*{Acknowledgments}
Yilie Huang acknowledges financial support from the Start-up Fund of The Hong Kong Polytechnic University (Project ID: P0063874).

\bibliography{caps_ts}

\end{document}